\pdfoutput=1
\documentclass[runningheads]{llncs}
\usepackage[T1]{fontenc}
\usepackage{lmodern}
\usepackage{cite}
\usepackage{graphicx}
\usepackage{xcolor}
\usepackage{amsmath}
\usepackage{tabularx}
\usepackage{multirow}
\usepackage{algorithm}
\usepackage{algpseudocode}
\usepackage{placeins}
\usepackage{flafter}
\usepackage[colorlinks=true,linkcolor=blue,citecolor=blue,urlcolor=blue]{hyperref}
\newcolumntype{Y}{>{\centering\arraybackslash}X}
\begin{document}
\title{God-Hand: An Egocentric Hand Tracking Framework for Inaccurate Bounding-Box Labels}
\titlerunning{God-Hand: Egocentric Hand Tracking}

\author{Dae Hyeon Choe\inst{1,3}\orcidID{0009-0004-2037-8761} \and
Eunji Lim\inst{2,3} \and
Woojin Lee\inst{3} \and
Taejoon Park\inst{3}}
\authorrunning{D. H. Choe et al.}

\institute{
Interdisciplinary Program of Medical Informatics,
Seoul National University College of Medicine, Seoul, Republic of Korea
\and
Interdisciplinary Program in Bioengineering, Graduate School,
Seoul National University, Seoul, Republic of Korea
\and
Department of Transdisciplinary Medicine,
Seoul National University Hospital, Seoul, Republic of Korea
\\[4pt]\email{dablro12@snu.ac.kr}}

\maketitle

\begin{abstract}
Hand detection and tracking in egocentric video are crucial for medical applications such as surgery and emergency care. However, challenges such as noisy labels, occlusions, and rapid hand movements can hinder model performance. This study proposes God-Hand, an efficient hand-tracking framework using a glove classifier, real-time object detection, and multi-object tracking. A uniform video downsampling method reduces computation, while a Box Trimmer handles noisy annotations. Our method ranked first in the hand-tracking task of the MICCAI Trauma THOMPSON Challenge 2025 (MOTA 0.5088 on the hidden test set) and consistently improves detection accuracy and tracking stability. For instance, applying the Box Trimmer increased mAP@50 by 4.3\%, and glove use improved tracking performance, with MOTA rising from 0.715 to 0.869. Our approach provides an effective solution for hand tracking in medical settings. The code is available at \url{https://github.com/dablro12/GodHand}.

\end{abstract}

\section{Introduction}
\subsection{Background}
In operating rooms and emergency care, hand movements are central to the execution of procedures~\cite{zhang2021a,kapi2017}. Since most actions are seen from the clinician's first-person view, continuous awareness of hand positions, gestures, trajectories, and instrument usage is essential to understanding the context of a procedure and detecting potential errors~\cite{zhang2021a,huang2011,kim2015,chadebecq2020}. Automated hand tracking in clinical and instructional videos provides quantitative information that can aid phase recognition, skill assessment, and time optimization~\cite{rios2023,yang2024,gao2014}. Its significance has grown alongside advances in medical robotics, skills training, and data-driven practice~\cite{wen2014,bkheet2023,papo2025}.

\begin{figure}
  \centering
  \includegraphics[width=0.85\linewidth]{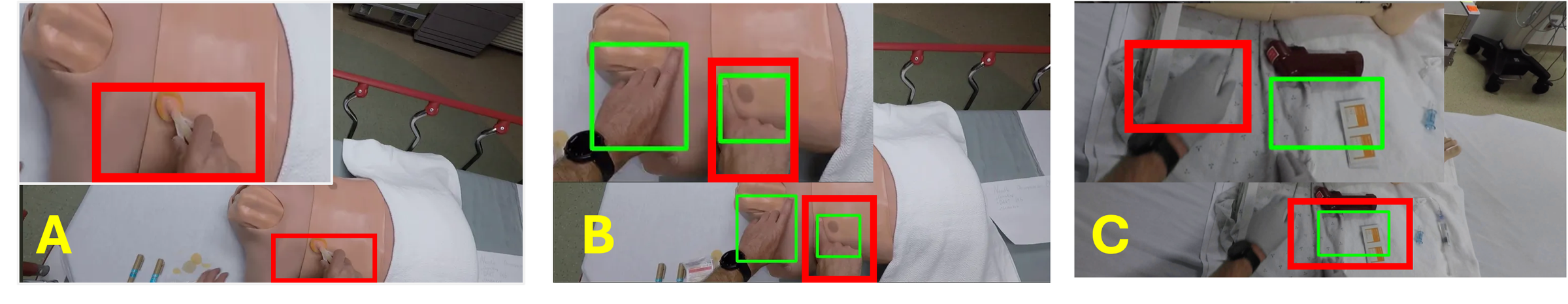}
  \caption{Examples of annotation issues: (A) a frame with a missing hand annotation; (B) a frame with an imprecise hand annotation; (C) a frame with an incorrect hand annotation. Frames from the Trauma THOMPSON dataset~\cite{zhuo2026data,zhuo2025dataverse}.}
  \label{fig:issues}
\end{figure}

However, egocentric capture also introduces camera shake, fast hand motion, third-party occlusions, and out-of-view events, which degrade detection accuracy and tracking consistency~\cite{kapi2017,papo2025,dunnhofer2023}. The available labels are often inaccurate as well (Fig.~\ref{fig:issues}). Practical systems therefore need to be robust to both visual confounders and label noise at a manageable computational cost.

\subsection{Related Work}
Egocentric hand detection and tracking support the analysis of surgical videos, particularly for understanding phase transitions and hand--tool interactions~\cite{zhang2021a,dunnhofer2023,fujii2024phase,plizzari2024}. Open datasets such as EgoSurgery provide many hand and tool annotations, but biases specific to certain procedures limit their transfer to other bimanual techniques~\cite{fujii2024phase,fujii2024tool}. Outside the medical domain, head-mounted displays have been widely used to capture egocentric views for hand tracking and pose estimation; the resulting datasets support three-dimensional hand tracking and six-degree-of-freedom object pose estimation~\cite{banerjee2025}.

Classical object detectors struggle with illumination changes, glare, and the appearance shifts caused by gloves. Modern convolutional detectors can be more robust to these conditions and can run in real time~\cite{fujii2024tool,kukartsev2024}. Transformer-based detectors, which use global attention and set-based matching, handle crowded scenes well, but many have high computational and memory requirements~\cite{zong2023,carion2020}.

Multi-object tracking (MOT) is often based on SORT, which uses Kalman filtering and Hungarian matching to link detections across frames. This approach is simple and reproducible but has limited long-term identity consistency~\cite{wang2020,bewley2016,kalman1960,kuhn1955}. DeepSORT adds re-identification features, which improves identity consistency at additional computational cost~\cite{wojke2017,liang2022}. Work on open surgical video also highlights frame-level supervision, occlusion, and changes in skin appearance as obstacles to robust hand tracking~\cite{papo2025,goodman2024}.

\section{Method}
\subsection{Overview}
\begin{figure}
  \centering
  \includegraphics[width=1.0\linewidth]{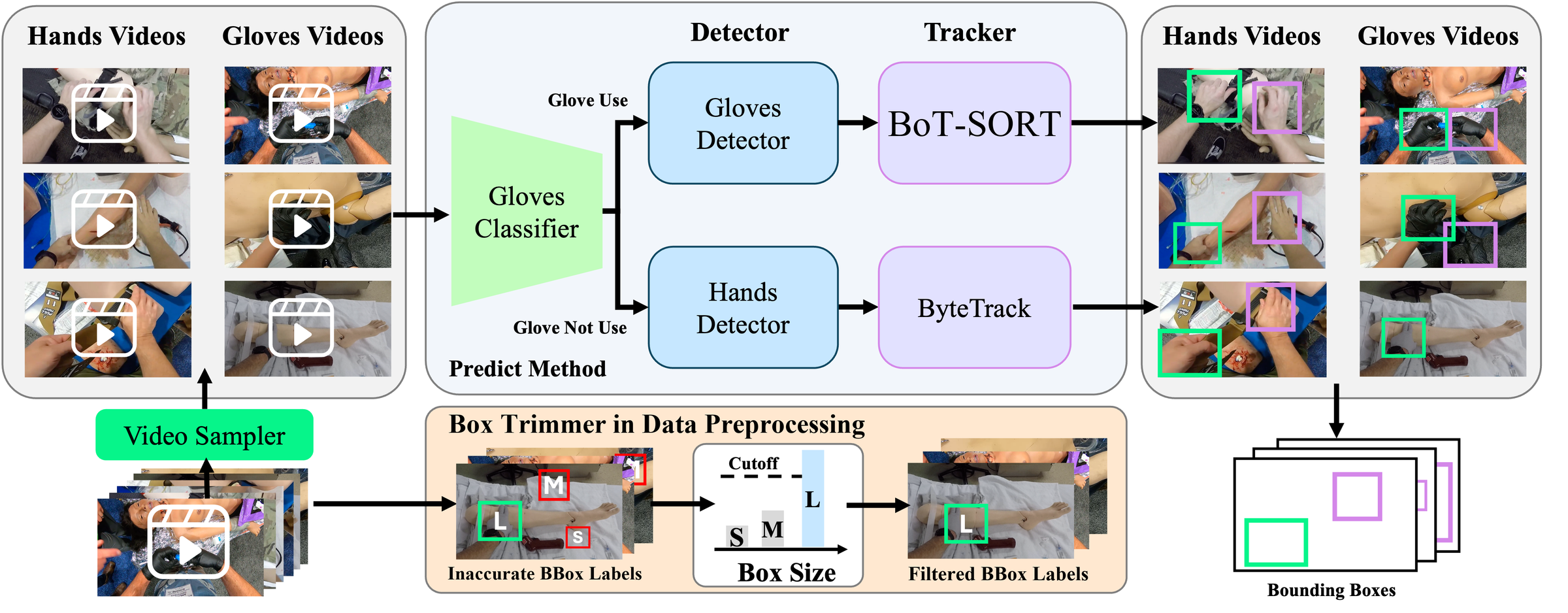}
  \caption{Overview of the proposed pipeline. Frames from the Trauma THOMPSON dataset~\cite{zhuo2026data,zhuo2025dataverse}.}
  \label{fig:pipeline}
\end{figure}
We propose a glove-gated framework that integrates four modules (Fig.~\ref{fig:pipeline}).
\begin{enumerate}
  \item \textbf{Video downsampler.} This module selects a small set of frames, evenly distributed across the video, and passes them to the glove classifier.
  \item \textbf{Glove classifier.} The classifier distinguishes glove from bare-hand videos, and the system selects the detector--tracker pipeline accordingly.
  \item \textbf{Detection.} For glove videos, where we expect hand boundaries to be clearer, we use YOLOv13-L for its lower computational cost. For bare-hand videos, we use SSD-Det, which is designed for training with inaccurate boxes.
  \item \textbf{Tracking.} BoT-SORT is used for glove videos and ByteTrack for bare-hand videos to maintain trajectories through occlusion and motion blur.
\end{enumerate}

\subsection{Video Downsampler and Routing}
\begin{algorithm}
  \caption{Uniform downsampling and glove-gated routing}
  \label{alg:downsample}
  \begin{algorithmic}[1]
    \Require Video frames $X_{1:T}$; sample count $S$ (we use $S=24$)
    \State $s \gets \max(1,\lfloor T/S \rfloor)$ \Comment{Sampling stride}
    \State $I \gets$ first $\min(S,T)$ indices of $\{1,\,1+s,\,1+2s,\dots\}$
    \State $n_{\text{glove}} \gets 0$; \quad $n_{\text{bare}} \gets 0$
    \For{each $i \in I$}
      \If{$\textsc{GloveClassifier}(X_i)=\text{glove}$}
        \State $n_{\text{glove}} \gets n_{\text{glove}}+1$
      \Else
        \State $n_{\text{bare}} \gets n_{\text{bare}}+1$
      \EndIf
    \EndFor
    \If{$n_{\text{bare}} > n_{\text{glove}}$}
      \State \textbf{Route} video to SSD-Det + ByteTrack
    \Else
      \State \textbf{Route} video to YOLOv13-L + BoT-SORT
    \EndIf
  \end{algorithmic}
\end{algorithm}

Given a video with $T$ frames, we sample $S=24$ frames at a constant stride across the timeline. This reduces the number of classifier evaluations from $T$ to $S$ while preserving temporal coverage. Each sampled frame is classified as glove or bare-hand, and the video is routed by majority vote, with ties resolved in favor of the glove pipeline (Algorithm~\ref{alg:downsample}). Because the sampling spans the whole video, routing is performed offline. To limit the total run time, the submitted system also falls back to the YOLOv13-L pipeline if SSD-Det inference takes longer than 240\,s.

\subsection{Glove Classifier}
We formulate glove recognition as binary image classification with the labels \textbf{glove} and \textbf{bare-hand}, using the compact YOLO11s-cls model~\cite{khanam2024}. The gate assigns the less expensive pipeline to glove videos, where we expected hand boundaries to be clearer, and the pipeline designed for inaccurate boxes to bare-hand videos.

\subsection{Hand Detection and Tracking}
\subsubsection{YOLOv13-L + BoT-SORT.}
Egocentric emergency videos contain small hands, frequent occlusions, glare, tool interactions, and rapid head motion. For glove videos we use YOLOv13-L, a one-stage detector that models high-order feature correlations with a hypergraph-based mechanism~\cite{lei2025}. BoT-SORT then links detections across frames~\cite{aharon2022}. It first matches high-confidence detections and then uses low-confidence detections to recover missed links, following ByteTrack~\cite{zhang2022}. It also models box width and height explicitly, compensates for camera motion, and can combine Intersection over Union (IoU) with appearance features. These components are designed to reduce identity switches when detections are imperfect.

\subsubsection{SSD-Det + ByteTrack.}
SSD-Det extends a multiple-instance detector with two self-distillation modules~\cite{wu2023}. Spatial Position Self-Distillation (SPSD) uses spatial information to refine the proposals generated from noisy boxes, and Spatial Identity Self-Distillation (SISD) predicts the spatial quality of each proposal, which is combined with the classification score to select the most reliable one. The detector is thereby designed to improve localization under inaccurate box labels.

ByteTrack associates both high- and low-confidence detections~\cite{zhang2022}. High-confidence detections are first matched to active tracks using a Kalman filter and IoU; low-confidence detections are then matched to the remaining tracks. The second stage aims to recover objects that are temporarily missed because of occlusion, glare, or motion blur.

\subsection{Dataset and Validation}
\begin{figure}
  \centering
  \includegraphics[width=1.0\linewidth]{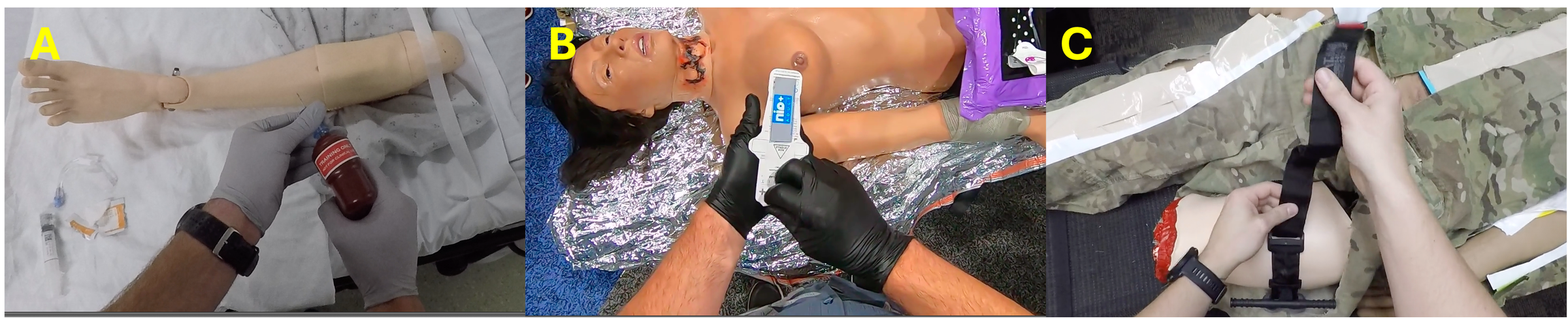}
  \caption{Representative frames from the Trauma THOMPSON dataset~\cite{zhuo2026data,zhuo2025dataverse}: (A) white gloves, (B) black gloves, (C) bare hands.}
  \label{fig:dataset}
\end{figure}

We use the egocentric emergency-care videos of the MICCAI Trauma THOMPSON Challenge 2025~\cite{zhuo2026data,zhuo2025dataverse,zhuo2026overview} (Fig.~\ref{fig:dataset}). Our training data comprise 20 mannequin-based procedures, of which 13 show gloved and 7 show bare hands. They are annotated with frame-level boxes for the \textit{left hand} and the \textit{right hand}. Our label audit revealed three recurrent issues: partial hand coverage, missing boxes on visible hands, and boxes on non-hand regions. Third-party and partially visible hands are also frequent.

For detection and tracking, we used five video-level splits, each with 16 training and 4 validation videos. Within a split, no video appears in both sets, which prevents temporal leakage. The splits are not a disjoint five-fold partition: 17 of the 20 videos appear in at least one validation set, three of them twice, and three videos are never used for validation. Means over the five splits should therefore be read as repeated hold-out estimates.

\subsection{Implementation Details}
\subsubsection{Box Trimmer for noisy annotations.}
\begin{figure}
  \centering
  \includegraphics[width=1.0\linewidth]{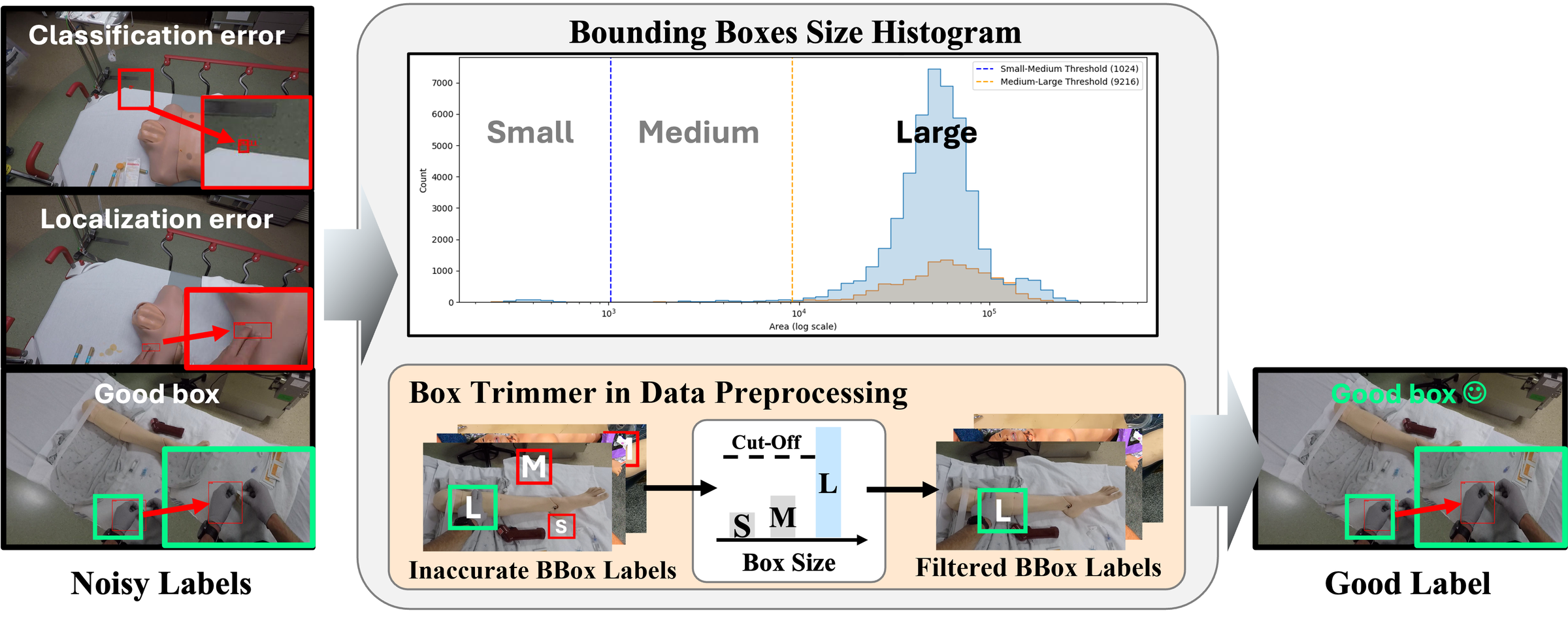}
  \caption{Distribution of bounding-box areas and the Box Trimmer preprocessing step. The dashed lines mark the COCO small/medium ($32^2$ px) and medium/large ($96^2$ px) boundaries for reference; the trimming cut-off itself is set per video. Frames from the Trauma THOMPSON dataset~\cite{zhuo2026data,zhuo2025dataverse}.}
  \label{fig:trimmer}
\end{figure}

To reduce label noise, we remove boxes with a very small area before detector training (Fig.~\ref{fig:trimmer}). For each video, we compute the normalized area $a = wh/(HW)$ of every box, where $w \times h$ is the box size and $H \times W$ the frame size, and discard boxes below the 5th percentile of $a$ within that video. In our label audit, very small boxes often corresponded to partial or misplaced labels; by construction, the filter keeps 95\% of the boxes in each video.

\subsubsection{Glove classifier and hand detectors.}
Table~\ref{tab:hyper} lists the training configuration of the models in the submitted system. YOLOv13-L was trained with mosaic, mixup, and copy--paste augmentation and early stopping (patience of 5 epochs). SSD-Det used a ResNet-101 backbone. In the split experiments, the SSD-Det training settings were not identical across all splits.

\begin{table}
  \caption{Training configuration of the models in the submitted system, taken from the arguments stored in the released checkpoints and configuration files. ``Auto'' denotes the automatic optimizer selection of the Ultralytics framework.}
  \label{tab:hyper}
  \centering
  \footnotesize
  \renewcommand{\arraystretch}{1.1}
  \begin{tabularx}{\linewidth}{@{}lYYY@{}}
    \hline
    & \textbf{YOLO11s-cls} & \textbf{YOLOv13-L} & \textbf{SSD-Det} \\
    \hline
    Input size & $224\times224$ & $640\times640$ & up to $1333\times800$ \\
    Maximum epochs & 5 & 30 & 4 \\
    Batch size & 256 & 16 & 7 \\
    Optimizer & Auto & Auto & Adam \\
    Initial learning rate & Auto & Auto & $3.0\times10^{-4}$ \\
    Scheduler & Linear & Linear & Cosine annealing \\
    \hline
  \end{tabularx}
\end{table}

\subsection{Evaluation Metrics}
\subsubsection{Glove classification.}
We report accuracy, precision, recall, F1, and the area under the ROC curve (AUC)~\cite{hossin2015}.

\subsubsection{Hand detection.}
We report precision, recall, and mean average precision at an IoU threshold of 0.50 (mAP@50)~\cite{lin2014,padilla2020}.

\subsubsection{Hand tracking.}
We adopt the CLEAR MOT metrics, Multiple Object Tracking Accuracy (MOTA) and Multiple Object Tracking Precision (MOTP)~\cite{bernardin2008}:
\[
\mathrm{MOTA}=1-\frac{\sum_t(\mathrm{FN}_t+\mathrm{FP}_t+\mathrm{IDSW}_t)}{\sum_t \mathrm{GT}_t},
\qquad
\mathrm{MOTP}=\frac{\sum_t\sum_i d_{i,t}}{\sum_t c_t},
\]
where $d_{i,t}=1-\mathrm{IoU}$ for matched pairs and $c_t$ is the number of matches in frame $t$. Higher MOTA and lower MOTP are better.

\section{Results}
\subsection{Challenge Result}
In the official evaluation, God-Hand ranked first in the hand-tracking task with a MOTA of 0.5088 on the hidden test set; the second-ranked team scored 0.3417~\cite{zhuo2026overview}. Our score is lower than the mean MOTA in our split experiments. The organizers note that the test set introduced just-in-time (JIT) procedures, which were a challenge across submissions~\cite{zhuo2026overview}; we have not analyzed the causes of the gap further.

\subsection{Glove Classifier}
As summarized in Table~\ref{tab:glove_cls}, the AUC was at least 0.93 on Splits~1--4, peaking at 0.995 (Split~2) and 0.990 (Split~3). On Split~5 the classifier fell to near chance (AUC 0.557), with a bare-hand recall of 0.008.

\begin{table}
  \caption{Frame-level glove classification results on the five splits.}
  \label{tab:glove_cls}
  \centering
  \scriptsize
  \setlength{\tabcolsep}{3.5pt}
  \renewcommand{\arraystretch}{1.05}
  \resizebox{\linewidth}{!}{%
  \begin{tabular}{c l c c c c c}
    \hline
    \textbf{Split} & \textbf{Condition} & \textbf{Accuracy} & \textbf{Recall} & \textbf{Precision} & \textbf{F1} & \textbf{AUC} \\
    \hline
    1 & Glove      & 0.804 & 0.985 & 0.758 & 0.857 & 0.941 \\
      & Bare-hand  &   --  & 0.538 & 0.960 & 0.690 &   --  \\
    2 & Glove      & 0.890 & 0.995 & 0.842 & 0.912 & 0.995 \\
      & Bare-hand  &   --  & 0.753 & 0.990 & 0.855 &   --  \\
    3 & Glove      & 0.968 & 0.962 & 0.999 & 0.980 & 0.990 \\
      & Bare-hand  &   --  & 0.998 & 0.851 & 0.919 &   --  \\
    4 & Glove      & 0.805 & 0.957 & 0.776 & 0.857 & 0.931 \\
      & Bare-hand  &   --  & 0.567 & 0.893 & 0.694 &   --  \\
    5 & Glove      & 0.541 & 0.697 & 0.707 & 0.702 & 0.557 \\
      & Bare-hand  &   --  & 0.008 & 0.007 & 0.008 &   --  \\
    \hline
    \textbf{Mean ($\pm$ SD)} & Glove     & $0.802\ (\pm 0.161)$ & $0.919\ (\pm 0.125)$ & $0.816\ (\pm 0.113)$ & $0.862\ (\pm 0.103)$ & $0.883\ (\pm 0.184)$ \\
                       & Bare-hand &         --            & $0.573\ (\pm 0.365)$ & $0.740\ (\pm 0.414)$ & $0.633\ (\pm 0.364)$ &        --            \\
    \hline
  \end{tabular}%
  }
\end{table}

\subsection{Hand Detection and Tracking}
\subsubsection{Detector comparison.}
As summarized in Table~\ref{tab:realtime_det}, SSD-Det had the highest mean mAP@50 (0.784). YOLOv13-L ranked third of six (0.776) and had the lowest reported FLOPs (88.4\,G). The differences between detectors are small relative to the reported standard deviations.

\begin{table}
  \caption{Detection accuracy of the base detectors over the five splits, with reported FLOPs. For SSD-Det and YOLOv13-L, the SD is the average of the split-level SDs in Table~\ref{tab:detection_cv}; the SDs across the five split means are 0.076 and 0.071. The SDs of the other detectors are as recorded and may not use the same definition.}
  \label{tab:realtime_det}
  \centering
  \setlength{\tabcolsep}{6pt}
  \renewcommand{\arraystretch}{1}
  \begin{tabular}{lccc}
    \hline
    \textbf{Detection Model} & \textbf{mAP@50 (Mean) $\uparrow$} & \textbf{mAP@50 (SD)} & \textbf{FLOPs (G)} \\
    \hline
    RT-DETR-R50 \cite{zhao2024}  & 0.7555 & 0.2130 & 136.0 \\
    YOLO11x \cite{khanam2024}      & 0.7610 & 0.1850 & 194.9 \\
    Co-DETR \cite{zong2023}       & 0.7706 & 0.1872 & -- \\
    YOLOv13x \cite{lei2025}      & 0.7765 & 0.1640 & 199.2 \\
    YOLOv13-L \cite{lei2025}     & 0.7760 & 0.0520 & 88.4 \\
    SSD-Det \cite{wu2023}       & \textbf{0.7840} & 0.1880 & -- \\
    \hline
  \end{tabular}
\end{table}

\subsubsection{Detection under noisy labels.}
Table~\ref{tab:detection_cv} compares the two detectors used in the pipeline. The mean mAP@50 of SSD-Det was 0.007 higher than that of YOLOv13-L, but SSD-Det was better on only two of the five splits. The clearer difference was in recall (0.961 vs.\ 0.744).

\begin{table}
  \caption{Detection results of the two selected detectors per split. The SD in the Mean rows is the average of the split-level SDs.}
  \label{tab:detection_cv}
  \centering
  \setlength{\tabcolsep}{5pt}
  \renewcommand{\arraystretch}{1.12}
  \scriptsize
  \resizebox{\linewidth}{!}{%
  \begin{tabular}{l l cc cc cc}
    \hline
    \textbf{Model} & \textbf{Split} &
    \multicolumn{2}{c}{\textbf{mAP@50 $\uparrow$}} &
    \multicolumn{2}{c}{\textbf{Precision $\uparrow$}} &
    \multicolumn{2}{c}{\textbf{Recall $\uparrow$}} \\
    & & mean & SD & mean & SD & mean & SD \\
    \hline
    YOLOv13-L \cite{lei2025} & Split 1 & 0.701 & 0.012 & 0.742 & 0.044 & 0.655 & 0.029 \\
                           & Split 2 & 0.714 & 0.071 & 0.738 & 0.011 & 0.704 & 0.039 \\
                           & Split 3 & 0.875 & 0.072 & 0.884 & 0.044 & 0.843 & 0.092 \\
                           & Split 4 & 0.807 & 0.056 & 0.826 & 0.079 & 0.800 & 0.002 \\
                           & Split 5 & 0.785 & 0.047 & 0.851 & 0.064 & 0.722 & 0.013 \\
                           & \textbf{Mean} & \textbf{0.776} & \textbf{0.052} & \textbf{0.808} & \textbf{0.048} & \textbf{0.744} & \textbf{0.035} \\
    \hline
    SSD-Det \cite{wu2023}   & Split 1 & 0.675 & 0.240 & 0.705 & 0.216 & 0.942 & 0.082 \\
                           & Split 2 & 0.822 & 0.134 & 0.839 & 0.143 & 0.980 & 0.012 \\
                           & Split 3 & 0.880 & 0.070 & 0.901 & 0.068 & 0.977 & 0.014 \\
                           & Split 4 & 0.760 & 0.285 & 0.794 & 0.257 & 0.938 & 0.080 \\
                           & Split 5 & 0.781 & 0.210 & 0.804 & 0.202 & 0.968 & 0.022 \\
                           & \textbf{Mean} & \textbf{0.784} & \textbf{0.188} & \textbf{0.809} & \textbf{0.177} & \textbf{0.961} & \textbf{0.042} \\
    \hline
  \end{tabular}%
  }
\end{table}

\subsubsection{Glove and bare-hand videos.}
As shown in Table~\ref{tab:tracker_results}, mean MOTA was higher on glove than on bare-hand videos for both pipelines: 0.869 vs.\ 0.715 for SSD-Det + ByteTrack and 0.840 vs.\ 0.695 for YOLOv13-L + BoT-SORT. The order was reversed for SSD-Det + ByteTrack on Split~3 and for both pipelines on Split~5. SSD-Det + ByteTrack had the higher mean MOTA in both conditions, but the differences (0.029 and 0.020) are small relative to the split-level variation, whereas YOLOv13-L + BoT-SORT had the lower (better) MOTP. In our logs, the mean processing time per validation video was 40.4\,s for YOLOv13-L + BoT-SORT and 92.3\,s for SSD-Det + ByteTrack.

\begin{table}
\caption{Tracking results for glove and bare-hand videos. Values are mean $\pm$ SD over the validation videos of each split (the SD is zero where a split has only one such video); in the Mean rows both values are averaged over splits. MOTP is the mean $1-\mathrm{IoU}$ of matched pairs, so lower is better.}
\label{tab:tracker_results}
\centering
\scriptsize
\setlength{\tabcolsep}{6pt}
\renewcommand{\arraystretch}{1.2}
\begin{tabular}{l l l c c}
\hline
\textbf{Condition} & \textbf{Split} & \textbf{Tracker} & \textbf{MOTA} $\uparrow$ & \textbf{MOTP} $\downarrow$ \\
\hline
\multirow{12}{*}{\textbf{Glove}} & 1 & SSD-Det + ByteTrack & 0.891$\pm$0.071 & 0.343$\pm$0.037 \\
                                &         & YOLOv13-L + BoT-SORT & 0.845$\pm$0.086 & 0.254$\pm$0.016 \\
                                & 2 & SSD-Det + ByteTrack & 0.930$\pm$0.056 & 0.304$\pm$0.001 \\
                                &         & YOLOv13-L + BoT-SORT & 0.907$\pm$0.051 & 0.287$\pm$0.017 \\
                                & 3 & SSD-Det + ByteTrack & 0.897$\pm$0.062 & 0.323$\pm$0.027 \\
                                &         & YOLOv13-L + BoT-SORT & 0.944$\pm$0.018 & 0.275$\pm$0.061 \\
                                & 4 & SSD-Det + ByteTrack & 0.904$\pm$0.067 & 0.340$\pm$0.041 \\
                                &         & YOLOv13-L + BoT-SORT & 0.882$\pm$0.079 & 0.292$\pm$0.006 \\
                                & 5 & SSD-Det + ByteTrack & 0.723$\pm$0.197 & 0.426$\pm$0.135 \\
                                &         & YOLOv13-L + BoT-SORT & 0.621$\pm$0.152 & 0.330$\pm$0.027 \\
                                & \textbf{Mean} & \textbf{SSD-Det + ByteTrack} & \textbf{0.869$\pm$0.091} & 0.347$\pm$0.048 \\
                                &         & YOLOv13-L + BoT-SORT & 0.840$\pm$0.077 & 0.288$\pm$0.025 \\
\hline
\multirow{12}{*}{\textbf{Bare-hand}} & 1 & SSD-Det + ByteTrack & 0.453$\pm$0.048 & 0.523$\pm$0.182 \\
                                   &         & YOLOv13-L + BoT-SORT & 0.444$\pm$0.083 & 0.307$\pm$0.027 \\
                                   & 2 & SSD-Det + ByteTrack & 0.706$\pm$0.220 & 0.365$\pm$0.004 \\
                                   &         & YOLOv13-L + BoT-SORT & 0.723$\pm$0.148 & 0.334$\pm$0.006 \\
                                   & 3 & SSD-Det + ByteTrack & 0.972$\pm$0.000 & 0.359$\pm$0.000 \\
                                   &         & YOLOv13-L + BoT-SORT & 0.856$\pm$0.000 & 0.316$\pm$0.000 \\
                                   & 4 & SSD-Det + ByteTrack & 0.650$\pm$0.275 & 0.484$\pm$0.090 \\
                                   &         & YOLOv13-L + BoT-SORT & 0.697$\pm$0.178 & 0.341$\pm$0.020 \\
                                   & 5 & SSD-Det + ByteTrack & 0.795$\pm$0.000 & 0.454$\pm$0.000 \\
                                   &         & YOLOv13-L + BoT-SORT & 0.753$\pm$0.000 & 0.333$\pm$0.000 \\
                                   & \textbf{Mean} & \textbf{SSD-Det + ByteTrack} & \textbf{0.715$\pm$0.109} & 0.437$\pm$0.055 \\
                                   &         & YOLOv13-L + BoT-SORT & 0.695$\pm$0.082 & 0.326$\pm$0.011 \\
\hline
\end{tabular}
\end{table}

\subsubsection{Effect of the Box Trimmer.}
We examined the Box Trimmer with Co-DETR~\cite{zong2023}. As shown in Table~\ref{tab:boxtrimmer}, mAP@50 was higher with trimming on all five splits, with a mean increase from 0.852 to 0.889 (3.7 percentage points; exact Wilcoxon signed-rank test, two-sided $p=0.063$; the one-sided $p=0.031$ is the smallest value attainable with five splits, and the splits share videos, so they are not independent). Because the same filter was applied to the validation labels, the increase reflects both a change in the training data and the removal of small boxes from the evaluation, and the two effects cannot be separated here.

\begin{table}
  \caption{Effect of the Box Trimmer on Co-DETR (mAP@50 on the validation labels). Most runs were fine-tuned for one epoch; for the two runs trained longer (without trimming on Split~1, with trimming on Split~5), the first epoch gave the highest value and is reported. With trimming, the same filter was applied to the training and validation labels. The Mean column gives the relative change between the two means.}
  \label{tab:boxtrimmer}
  \centering
  \footnotesize
  \setlength{\tabcolsep}{5pt}
  \renewcommand{\arraystretch}{1.1}
  \begin{tabular}{lcccccc}
    \hline
    \textbf{Labels} & \textbf{Split 1} & \textbf{Split 2} & \textbf{Split 3} & \textbf{Split 4} & \textbf{Split 5} & \textbf{Mean} \\
    \hline
    Original & 0.849 & 0.864 & 0.897 & 0.863 & 0.789 & 0.852 \\
    Box Trimmer & 0.891 & 0.900 & 0.919 & 0.888 & 0.848 & \textbf{0.889} \\
    \hline
    Relative change & +4.9\% & +4.2\% & +2.5\% & +2.9\% & +7.5\% & +4.3\% \\
    \hline
  \end{tabular}
\end{table}

\FloatBarrier
\section{Discussion}
We examined three components of egocentric hand tracking under noisy labels: glove-based routing, detector choice, and label filtering. SSD-Det and YOLOv13-L had similar mean mAP@50, but SSD-Det had higher recall, whereas YOLOv13-L was less expensive to run. Mean MOTA was higher on glove than on bare-hand videos for both pipelines, although this did not hold on every split.

\subsubsection{Detector choice.}
\begin{figure}[!t]
  \centering
  \includegraphics[width=1.0\linewidth]{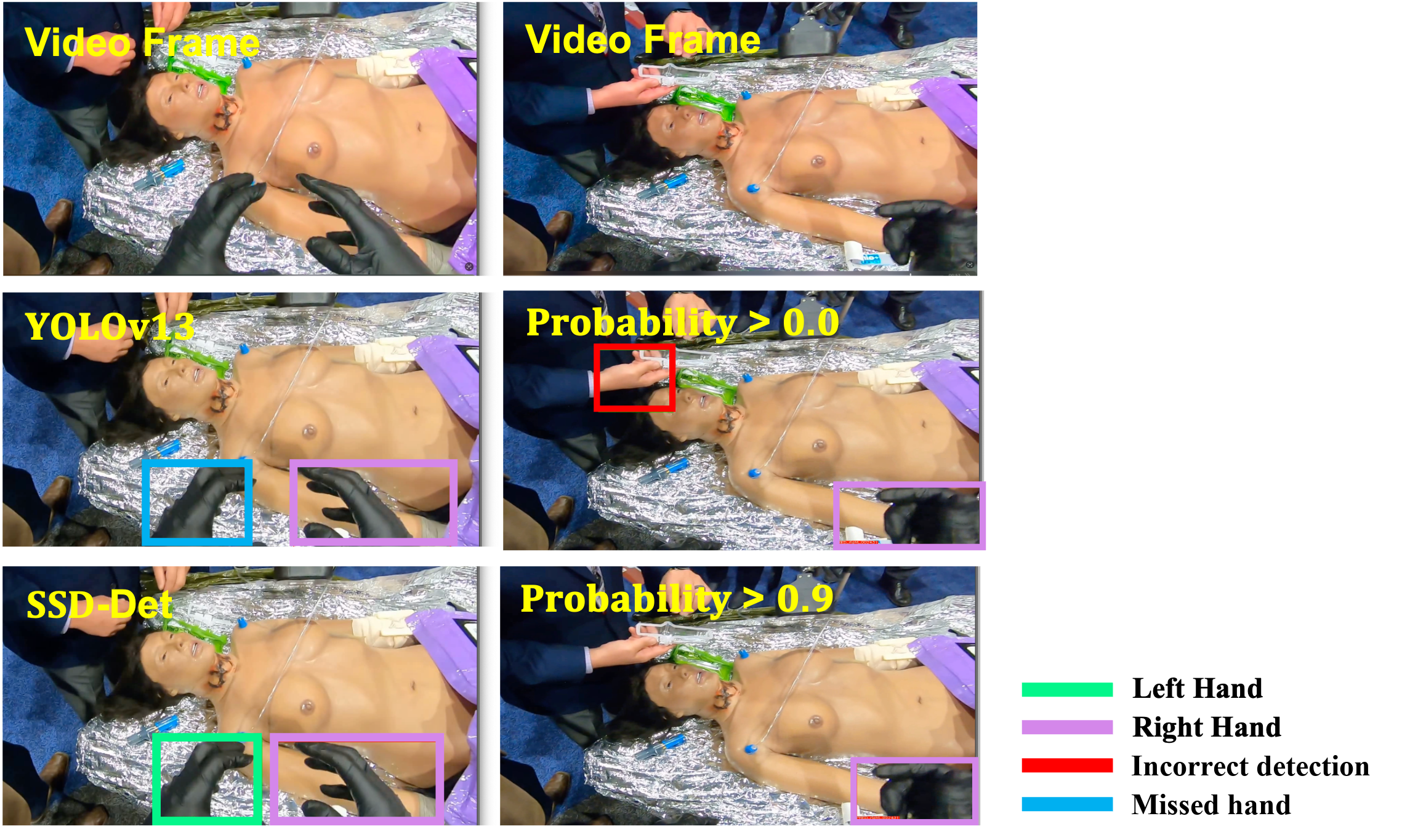}
  \caption{Qualitative examples from video P03\_42. Left: the same frame without predictions (top), with YOLOv13-L (middle), and with SSD-Det (bottom). Right: a frame without predictions (top) and SSD-Det detections at confidence thresholds of 0 (middle) and 0.9 (bottom). The patient is a mannequin. Frames from the Trauma THOMPSON dataset~\cite{zhuo2026data,zhuo2025dataverse}.}
  \label{fig:qualitative}
\end{figure}

Figure~\ref{fig:qualitative} shows representative frames. In this example, YOLOv13-L misses the left hand that SSD-Det detects, and raising the SSD-Det confidence threshold removes a spurious box on a third-party hand. When computation is limited, YOLOv13-L is a reasonable default; when recall under noisy labels is the priority, SSD-Det is preferable.

\subsubsection{Gloves and routing.}
Gloves may raise visual contrast and make detection steadier, but the glove and bare-hand groups consist of different videos, so the difference we observed cannot be attributed to gloves alone. Since SSD-Det + ByteTrack also had the higher mean MOTA on glove videos, assigning YOLOv13-L + BoT-SORT to these videos reflects computational cost rather than accuracy. Errors of the glove classifier, such as those on Split~5, can affect the whole system.

\subsection{Limitations}
Our split experiments use 20 videos from one dataset, with overlapping validation sets, so generalization to other rooms, lighting, skin tones, instruments, and camera mounts is not established. We did not compare the gated system with each single pipeline end to end, and we did not measure latency under controlled hardware conditions. Detector and tracker were always changed together, so their individual effects cannot be separated. The Box Trimmer was evaluated with Co-DETR rather than with the detectors of the final system, and on trimmed validation labels. The validation labels contain the same kinds of noise as the training labels. Finally, we did not isolate how glove color and material interact with illumination or motion blur.

\subsection{Future Work}
We plan an end-to-end comparison of gated and single pipelines, an evaluation of the Box Trimmer on untrimmed and manually corrected labels, and a comparison of trackers under a fixed detector. We will also report HOTA, IDF1, and identity switches, analyze glove effects by color and material, and test the framework on other datasets.

\section{Conclusion}
We presented God-Hand, a glove-gated framework for egocentric hand detection and tracking with inaccurate bounding-box labels, which ranked first in the hand-tracking task of the MICCAI Trauma THOMPSON Challenge 2025. Both detector--tracker pipelines achieved higher mean MOTA on glove than on bare-hand videos, and filtering very small boxes was associated with higher detection scores when the validation labels were filtered in the same way. End-to-end evaluation of the routing step, controlled runtime measurement, and external validation are needed before clinical use can be considered.

\subsubsection*{Acknowledgments.}
We thank Youngbin Kong, Seoi Jeong, and Kyu Eun Lee (Seoul National University Hospital, Seoul, Republic of Korea) for their mentorship and constructive feedback. We also thank the MICCAI 2025 Trauma THOMPSON Challenge team for organizing the challenge and providing the dataset, and the dataset authors for permission to reproduce frames from the dataset. The Trauma THOMPSON dataset is supported by the US Army Medical Research and Development Command under Contract No.~W81XWH21C0119. The views, opinions, and/or findings contained in this paper are those of the authors and should not be construed as an official Department of the Army position, policy, or decision unless so designated by other documentation.

\subsubsection*{Data and code availability.}
The Trauma THOMPSON dataset is available from Harvard Dataverse~\cite{zhuo2025dataverse}. The official code is available at \url{https://github.com/dablro12/GodHand}. Trained weights have not yet been released, and the original label-conversion script and glove-classifier training script were not retained; the repository provides a re-implementation of the Box Trimmer.

\appendix
\section{Supplementary Material}

\subsection{Video-Level Splits}
Table~\ref{tab:splits} lists the validation videos of each split; the remaining 16 videos of the 20 form the training set. P03\_42, P04\_21, and P05\_28 are validated in two splits, and P04\_18, P04\_23 (glove), and P05\_29 (bare-hand) are never validated. The full listing is released as \texttt{training/folds.json} in the code repository.

\begin{table}[h]
  \caption{Validation videos per split. G: glove; B: bare-hand.}
  \label{tab:splits}
  \centering
  \footnotesize
  \renewcommand{\arraystretch}{1.1}
  \begin{tabular}{@{}l l c c@{}}
    \hline
    \textbf{Split} & \textbf{Validation videos} & \textbf{G} & \textbf{B} \\
    \hline
    1 & P03\_22 (G), P03\_42 (G), P04\_21 (B), P05\_28 (B) & 2 & 2 \\
    2 & P03\_12 (G), P04\_28 (G), P05\_02 (B), P05\_28 (B) & 2 & 2 \\
    3 & P03\_03 (G), P03\_08 (G), P04\_29 (G), P05\_05 (B) & 3 & 1 \\
    4 & P03\_10 (G), P03\_42 (G), P04\_21 (B), P05\_01 (B) & 2 & 2 \\
    5 & P02\_38 (G), P03\_11 (G), P04\_11 (G), P05\_23 (B) & 3 & 1 \\
    \hline
  \end{tabular}
\end{table}

\subsection{Full Training Configuration}
Table~\ref{tab:hyper_full} extends Table~\ref{tab:hyper} with the remaining settings and with Co-DETR, which was used only in the Box Trimmer ablation. The SSD-Det values are those of the Split~1 configuration; as noted in Sect.~2.6, the SSD-Det settings were not identical across splits. A dash indicates the framework default.

\begin{table}[h]
  \caption{Training configuration of all models, from the stored checkpoint arguments and configuration files.}
  \label{tab:hyper_full}
  \centering
  \scriptsize
  \renewcommand{\arraystretch}{1.12}
  \resizebox{\linewidth}{!}{%
  \begin{tabular}{@{}lcccc@{}}
    \hline
    & \textbf{YOLO11s-cls} & \textbf{YOLOv13-L} & \textbf{SSD-Det} & \textbf{Co-DETR} \\
    \hline
    Backbone & YOLO11s & YOLOv13-L & ResNet-101 + FPN & ViT-L (Co-DINO) \\
    Input size & $224\times224$ & $640\times640$ & up to $1333\times800$ & up to $1333\times800$ \\
    Maximum epochs & 5 & 30 (patience 5) & 4 & 1 \\
    Batch size & 256 & 16 & 7 & 2 \\
    Optimizer & Auto & Auto & Adam & AdamW, layer decay 0.8 \\
    Initial learning rate & Auto & Auto & $3\times10^{-4}$ & $1\times10^{-4}$ \\
    Weight decay & -- & -- & $1\times10^{-4}$ & $1\times10^{-2}$ \\
    Schedule & Linear & Linear & Cosine, 1000-iter. warm-up & Cosine, 500-iter. warm-up \\
    Gradient clipping & -- & -- & 0.1 & 0.1 \\
    Augmentation & -- & scale 0.9, mosaic 1.0, & -- & -- \\
     & & mixup 0.15, copy--paste 0.5 & & \\
    Random seed & -- & 42 & 0 & 0 \\
    \hline
  \end{tabular}}
\end{table}

\subsection{Tracking Errors}
Table~\ref{tab:fpfn} reports the false positives (FP) and false negatives (FN) per validation video underlying Table~\ref{tab:tracker_results}, averaged over the five splits. YOLOv13-L + BoT-SORT produced fewer false positives and more false negatives than SSD-Det + ByteTrack in both conditions, consistent with the recall difference in Table~\ref{tab:detection_cv}.

\begin{table}[h]
  \caption{False positives and false negatives per validation video (mean over splits $\pm$ average split-level SD).}
  \label{tab:fpfn}
  \centering
  \footnotesize
  \renewcommand{\arraystretch}{1.1}
  \begin{tabular}{@{}l l c c@{}}
    \hline
    \textbf{Condition} & \textbf{Pipeline} & \textbf{FP $\downarrow$} & \textbf{FN $\downarrow$} \\
    \hline
    Glove & SSD-Det + ByteTrack & $318.8 \pm 239.9$ & $109.0 \pm 77.4$ \\
          & YOLOv13-L + BoT-SORT & $219.1 \pm 124.8$ & $333.1 \pm 250.8$ \\
    Bare-hand & SSD-Det + ByteTrack & $352.9 \pm 204.9$ & $219.8 \pm 55.4$ \\
              & YOLOv13-L + BoT-SORT & $153.7 \pm 65.1$ & $490.4 \pm 86.0$ \\
    \hline
  \end{tabular}
\end{table}


\begin{thebibliography}{99}
\bibitem{zhang2021a}
Zhang, M., et al.: Using computer vision to automate hand detection and tracking of surgeon movements in videos of open surgery. In: \emph{AMIA Annual Symposium Proceedings 2020}, pp.~1373--1382 (2021)

\bibitem{kapi2017}
Kapi, E.: Surgeon-manipulated live surgery video recording apparatuses: personal experience and review of literature. \emph{Aesthetic Plastic Surgery} \textbf{41}(3), 738--746 (2017)

\bibitem{huang2011}
Huang, F.C., et al.: Learning kinematic constraints in laparoscopic surgery. \emph{IEEE Transactions on Haptics} \textbf{5}(4), 356--364 (2012)

\bibitem{kim2015}
Kim, F.J., et al.: Current issues in patient safety in surgery: a review. \emph{Patient Safety in Surgery} \textbf{9}(1), 26 (2015)

\bibitem{chadebecq2020}
Chadebecq, F., et al.: Computer vision in the surgical operating room. \emph{Visceral Medicine} \textbf{36}(6), 456--462 (2020)

\bibitem{rios2023}
R\'ios, M.S., et al.: Cholec80-CVS: An open dataset with an evaluation of Strasberg's critical view of safety for AI. \emph{Scientific Data} \textbf{10}(1), 194 (2023)

\bibitem{yang2024}
Yang, H.Y., et al.: Deep learning-based surgical phase recognition in laparoscopic cholecystectomy. \emph{Annals of Hepato-Biliary-Pancreatic Surgery} \textbf{28}(4), 466--473 (2024)

\bibitem{gao2014}
Gao, Y., et al.: JHU-ISI Gesture and Skill Assessment Working Set (JIGSAWS): A surgical activity dataset for human motion modeling. In: \emph{MICCAI Workshop: M2CAI}, p.~3 (2014)

\bibitem{wen2014}
Wen, R., et al.: Hand gesture guided robot-assisted surgery based on a direct augmented reality interface. \emph{Computer Methods and Programs in Biomedicine} \textbf{116}(2), 68--80 (2014)

\bibitem{bkheet2023}
Bkheet, E., et al.: Using hand pose estimation to automate open surgery training feedback. \emph{International Journal of Computer Assisted Radiology and Surgery} \textbf{18}(7), 1279--1285 (2023)

\bibitem{papo2025}
Papo, R., et al.: RoHan: Robust Hand Detection in Operation Room. \emph{arXiv preprint} arXiv:2501.08115 (2025)

\bibitem{dunnhofer2023}
Dunnhofer, M., et al.: Visual object tracking in first person vision. \emph{International Journal of Computer Vision} \textbf{131}(1), 259--283 (2023)

\bibitem{fujii2024phase}
Fujii, R., et al.: EgoSurgery-Phase: a dataset of surgical phase recognition from egocentric open surgery videos. In: \emph{MICCAI}. Springer, Cham, pp.~187--196 (2024)

\bibitem{plizzari2024}
Plizzari, C., et al.: An outlook into the future of egocentric vision. \emph{International Journal of Computer Vision} \textbf{132}(11), 4880--4936 (2024)

\bibitem{banerjee2025}
Banerjee, P., et al.: HOT3D: Hand and object tracking in 3D from egocentric multi-view videos. In: \emph{Proceedings of the CVPR}, pp.~7061--7071 (2025)

\bibitem{fujii2024tool}
Fujii, R., Saito, H., Kajita, H.: EgoSurgery-Tool: a dataset of surgical tool and hand detection from egocentric open surgery videos. \emph{arXiv preprint} arXiv:2406.03095 (2024)

\bibitem{kukartsev2024}
Kukartsev, V.V., et al.: Deep learning for object detection in images: development and evaluation of the YOLOv8 model using Ultralytics and Roboflow libraries. In: \emph{Software Engineering Methods Design and Application}. LNNS. Springer, Cham, pp.~629--637 (2024)

\bibitem{zong2023}
Zong, Z., Song, G., Liu, Y.: DETRs with collaborative hybrid assignments training. In: \emph{Proceedings of the IEEE/CVF International Conference on Computer Vision}, pp.~6748--6758 (2023)

\bibitem{carion2020}
Carion, N., et al.: End-to-end object detection with transformers. In: \emph{European Conference on Computer Vision}. Springer, Cham, pp.~213--229 (2020)

\bibitem{zhao2024}
Zhao, Y., et al.: DETRs beat YOLOs on real-time object detection. In: \emph{Proceedings of the IEEE/CVF Conference on Computer Vision and Pattern Recognition}, pp.~16965--16974 (2024)

\bibitem{wang2020}
Wang, Z., et al.: Towards real-time multi-object tracking. In: \emph{European Conference on Computer Vision}. Springer, Cham, pp.~107--122 (2020)

\bibitem{bewley2016}
Bewley, A., et al.: Simple online and realtime tracking. In: \emph{2016 IEEE International Conference on Image Processing (ICIP)}, pp.~3464--3468 (2016)

\bibitem{kalman1960}
Kalman, R.E.: A new approach to linear filtering and prediction problems. \emph{Journal of Basic Engineering} \textbf{82}(1), 35--45 (1960)

\bibitem{kuhn1955}
Kuhn, H.W.: The Hungarian method for the assignment problem. \emph{Naval Research Logistics Quarterly} \textbf{2}(1--2), 83--97 (1955)

\bibitem{wojke2017}
Wojke, N., Bewley, A., Paulus, D.: Simple online and realtime tracking with a deep association metric. In: \emph{2017 IEEE International Conference on Image Processing (ICIP)}, pp.~3645--3649 (2017)

\bibitem{liang2022}
Liang, C., et al.: Rethinking the competition between detection and ReID in multi-object tracking. \emph{IEEE Transactions on Image Processing} \textbf{31}, 3182--3196 (2022)

\bibitem{goodman2024}
Goodman, E.D., et al.: Analyzing surgical technique in diverse open surgical videos with multitask machine learning. \emph{JAMA Surgery} \textbf{159}(2), 185--192 (2024)

\bibitem{khanam2024}
Khanam, R., Hussain, M.: YOLOv11: An overview of the key architectural enhancements. \emph{arXiv preprint} arXiv:2410.17725 (2024)

\bibitem{lei2025}
Lei, M., et al.: YOLOv13: Real-Time Object Detection with Hypergraph-Enhanced Adaptive Visual Perception. \emph{arXiv preprint} arXiv:2506.17733 (2025)

\bibitem{aharon2022}
Aharon, N., Orfaig, R., Bobrovsky, B.-Z.: BoT-SORT: Robust associations multi-pedestrian tracking. \emph{arXiv preprint} arXiv:2206.14651 (2022)

\bibitem{wu2023}
Wu, D., et al.: Spatial self-distillation for object detection with inaccurate bounding boxes. In: \emph{Proceedings of the IEEE/CVF International Conference on Computer Vision}, pp.~6855--6865 (2023)

\bibitem{zhang2022}
Zhang, Y., et al.: ByteTrack: Multi-object tracking by associating every detection box. In: \emph{European Conference on Computer Vision}. Springer, Cham, pp.~1--21 (2022)

\bibitem{zhuo2026data}
Zhuo, Y., et al.: An egocentric life-saving interventional procedure dataset of actions, medical questions, maneuvers and tools. \emph{Scientific Data} \textbf{13}, 51 (2026). \url{https://doi.org/10.1038/s41597-025-06365-y}

\bibitem{zhuo2025dataverse}
Zhuo, Y.: Trauma THOMPSON Dataset. Harvard Dataverse (2025). \url{https://doi.org/10.7910/DVN/V5BTRU}

\bibitem{zhuo2026overview}
Zhuo, Y., et al.: Overview of the Trauma THOMPSON Challenge at MICCAI 2025. In: \emph{AI for Real-Time Tumor Tracking in MRI-Guided Radiotherapy and Trauma Procedure Understanding}. LNCS. Springer, Cham, pp.~73--91 (2026). \url{https://doi.org/10.1007/978-3-032-35046-6_8}

\bibitem{hossin2015}
Hossin, M., Sulaiman, M.N.: A review on evaluation metrics for data classification evaluations. \emph{International Journal of Data Mining \& Knowledge Management Process} \textbf{5}(2), 1--11 (2015)

\bibitem{lin2014}
Lin, T.-Y., et al.: Microsoft COCO: common objects in context. In: \emph{European Conference on Computer Vision}. Springer, Cham, pp.~740--755 (2014)

\bibitem{padilla2020}
Padilla, R., Netto, S.L., da Silva, E.A.B.: A survey on performance metrics for object-detection algorithms. In: \emph{2020 International Conference on Systems, Signals and Image Processing (IWSSIP)}, pp.~237--242 (2020)

\bibitem{bernardin2008}
Bernardin, K., Stiefelhagen, R.: Evaluating multiple object tracking performance: the CLEAR MOT metrics. \emph{EURASIP Journal on Image and Video Processing} 2008(1), 246309 (2008)

\end{thebibliography}
\end{document}